\pdfoutput=1
\documentclass[11pt]{article}

\usepackage[preprint]{acl}

\usepackage{times}
\usepackage{latexsym}
\usepackage[T1]{fontenc}
\usepackage[utf8]{inputenc}
\usepackage{microtype}
\usepackage{inconsolata}

\usepackage{graphicx}
\usepackage{amsmath}
\usepackage{amssymb}
\usepackage{amsthm}
\usepackage{booktabs}
\usepackage{array}
\usepackage{xcolor}

\newtheorem{observation}{Observation}
\newtheorem{proposition}{Proposition}
\newtheorem{lemma}{Lemma}
\theoremstyle{remark}
\newtheorem{remark}{Remark}

\newcommand{\E}{\mathbb{E}}
\newcommand{\KL}{D_{\mathrm{KL}}}
\newcommand{\ip}[2]{\langle #1,#2\rangle}

\title{When Predicting the Environment Hurts Control: Loss Normalization and Target Alignment in Multi-Turn LLM Agents}

\author{%
  \bfseries Zihang Yu\textsuperscript{1,}\thanks{\ Equal contribution.} \quad
  Ruitong Liu\textsuperscript{1,}\footnotemark[1]\textsuperscript{,}\thanks{\ Project leader.} \quad
  Siyuan Li\textsuperscript{2} \quad
  Junyu Lin\textsuperscript{3} \\[0.25em]
  \bfseries Yuxuan Tian\textsuperscript{3} \quad
  Xiaocen Liu\textsuperscript{4} \quad
  Lai Wei\textsuperscript{5} \\[0.45em]
  \mdseries \textsuperscript{1}Peking University \qquad
            \textsuperscript{2}Harbin Institute of Technology, Shenzhen \\
  \mdseries \textsuperscript{3}Institute of Automation, Chinese Academy of Sciences \\
  \mdseries \textsuperscript{4}Beihang University \qquad
            \textsuperscript{5}Dalian University of Technology \\[0.3em]
  \mdseries \texttt{yuzihang26@stu.pku.edu.cn}
}

\begin{document}
\maketitle

\begin{abstract}
Predicting environment observations alongside actions lets multi-turn LLM agents internalize world dynamics without external simulators, yet it can sharply degrade closed-loop control.
We show that whether observation supervision helps or hurts control depends on two factors: loss normalization across asymmetric token lengths and target alignment with executed actions.
First, sequence-level token pooling weights observations over actions by their length ratio.
When action cross-entropy stays unsaturated, inflated near-orthogonal observation gradients can crowd out action updates through AdamW's shared second moments.
Second, independently of scalar weights, misaligned or high-surprisal observation targets degrade execution or action legality even after action fitting saturates.
In development experiments across ScienceWorld, ALFWorld, and InterCode-SQL, we find that decoupling action and observation averages restores long-observation control and avoids severe reinforcement-learning drift and malformed syntax.
Across 1,509 pre-registered sealed tasks, we confirm two key empirical predictions.
Pooled loss lowers three-seed ScienceWorld success by 14.05 percentage points, while aligned targets beat same-database mismatches on unseen SQL databases by 4.48 percentage points; three remaining contrasts are non-significant.
Our findings suggest that effective joint supervision should pair decoupled token averages with causally aligned observation targets.
\end{abstract}
\section{Introduction}
\label{sec:intro}

Multi-turn language agents solve interactive tasks by reading environment feedback and emitting short control actions across many turns~\citep{yao2023react,ma2024agentboard}.
Standard supervised fine-tuning (SFT) masks observation tokens during behavioral cloning, discarding environment dynamics~\citep{chen2023fireact,zeng2024agenttuning,yin2024lumos}.
To internalize dynamics without separate world simulators~\citep{gu2025webdreamer,chae2025wma}, recent pipelines unmask observations inside one autoregressive policy~\citep{zhang2026actobs,zhang2026early,li2026word2world}.
They typically pool all unmasked tokens into one sequence-level cross-entropy (CE) average, following single-turn instruction tuning where prompt loss is often benign~\citep{shi2024instruction,huerta2024prompt,yu2025dapo}.
On interactive benchmarks, however, this pooled objective diverges sharply across domains.
On ScienceWorld, it improves offline next-state prediction yet drops closed-loop success by over 18 percentage points relative to action-only SFT; on InterCode-SQL, it slightly raises initial execution.
Why does predicting the environment hurt control in one regime yet help in another?

\begin{figure*}[t]
  \centering
  \includegraphics[width=\textwidth]{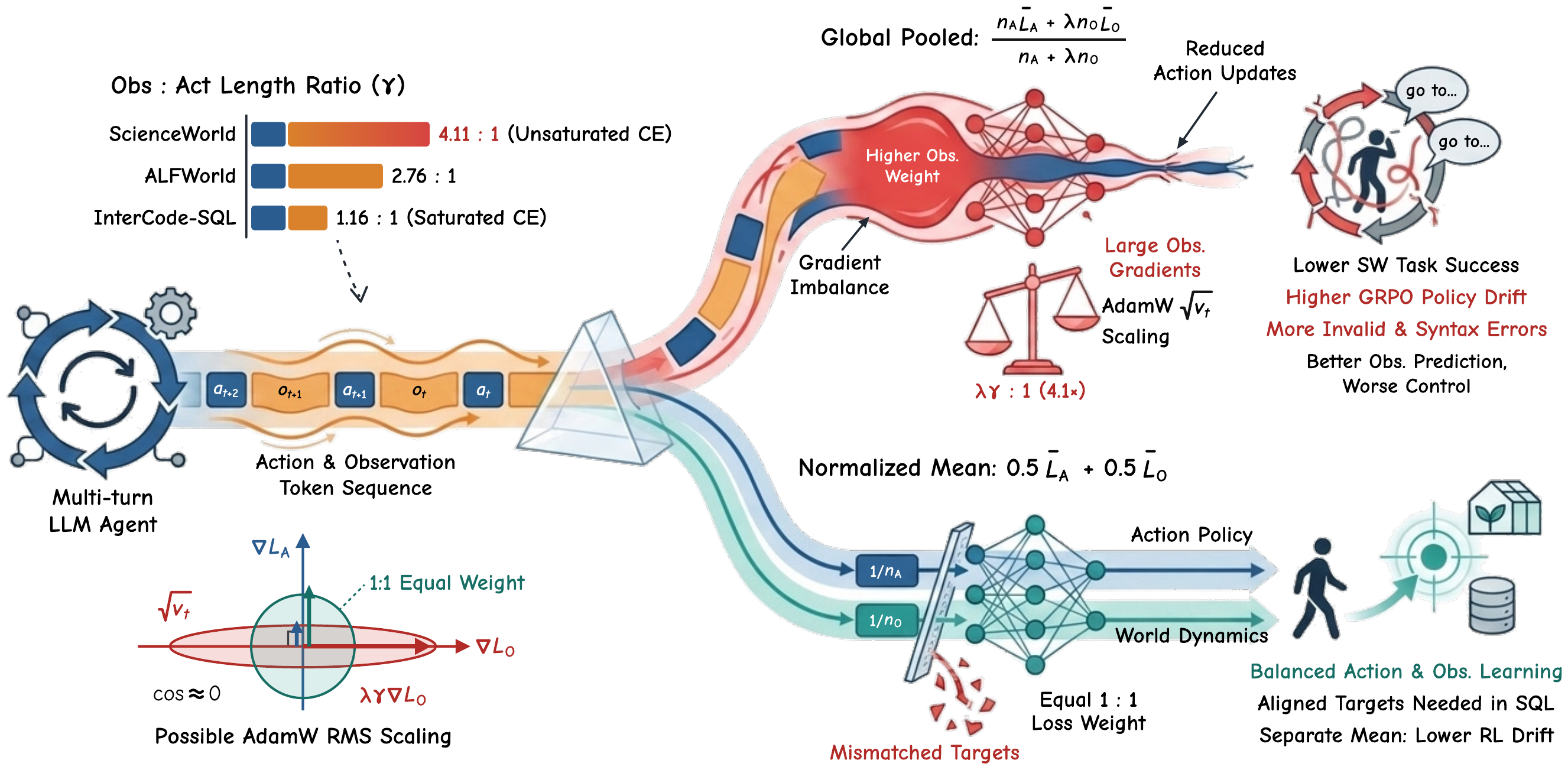}
  \caption{\textbf{Loss normalization and target alignment overview.} Left: the observation-to-action token ratio $\gamma$ spans $4.11{:}1$ in ScienceWorld to $1.16{:}1$ in InterCode-SQL, while near-orthogonal observation gradients can enlarge shared AdamW RMS denominators ($\sqrt{v_t}$). Top: Global Pooled (\S\ref{sec:setup}) shifts update weight toward observations and lowers ScienceWorld success. Bottom: Normalized Mean ($0.5\bar{L}_A+0.5\bar{L}_O$) equalizes loss weights, aligned targets preserve SQL execution, and Separate Mean reduces RL drift.}
  \label{fig:overview}
\end{figure*}

We show that this divergence is governed by two factors: loss normalization across asymmetric token lengths and target alignment with executed actions (Figure~\ref{fig:overview}).
First, sequence-level pooling weights observation loss over actions by the observation-to-action length ratio, which exceeds fourfold in ScienceWorld and nearly threefold in ALFWorld versus near parity in InterCode-SQL.
Whenever action CE remains unsaturated, inflated near-orthogonal observation gradients can crowd out action updates through AdamW's shared second moments~\citep{loshchilov2019adamw}; decoupling action and observation token averages removes this length bias at zero extra cost.
Second, balanced weighting alone is not enough, because misaligned or high-surprisal observation targets still degrade execution or action legality at fixed action weights even after action fitting saturates.

Downstream online Group Relative Policy Optimization (GRPO; \citealp{shao2024deepseekmath}) likewise reveals a sharp domain boundary: exploration washes out initialization gaps in saturated SQL, whereas ScienceWorld retains severe policy drift and malformed syntax.
To separate exploratory diagnosis from confirmatory claims, we run all mechanistic ablations on development splits and test five pre-specified contrasts once on 1,509 disjoint sealed tasks under an embargoed Open Science Framework (OSF) pre-registration~\citep{vanmiltenburg2021prereg}.

Our contributions are threefold:
\begin{itemize}
  \item \textbf{Weighting and budget diagnosis (\S\ref{sec:mechanism}, Observation~\ref{obs:weighting}, Lemma~\ref{lem:budget}, Remark~\ref{rem:adamw}):} We formalize exact pooling weights, prove gradient-descent and Kullback--Leibler (KL) anchored dilution bounds, and diagnose AdamW shared root-mean-square (RMS) crowding under unsaturated action budgets.
  \item \textbf{Normalization and target ablations (\S\ref{sec:exp_norm}--\S\ref{sec:exp_targets}, Lemma~\ref{lem:targets}):} We isolate weighting from target alignment via unanchored, learning-rate, same-database mismatch, and surprisal ablations, showing that decoupled averages prevent pooling degradation.
  \item \textbf{RL boundary and sealed verification (\S\ref{sec:exp_rl}--\S\ref{sec:confirmatory}, Proposition~\ref{prop:rl}):} We separate start gaps, policy drift, and syntax collapse under GRPO, and confirm ScienceWorld pooling degradation and SQL alignment gains on 1,509 sealed tasks.
\end{itemize}
\section{Problem Setup and Protocol}
\label{sec:setup}

In multi-turn episodes, an agent alternates between reading environment feedback and emitting actions.
For batch $b$, let $A_b$ and $O_b$ denote the shifted, unmasked action and observation token sets with sizes $n_A = |A_b| > 0$ and $n_O = |O_b| > 0$.
Define the observation-to-action token ratio $\gamma_b = n_O / n_A$, with mean token cross-entropies $\bar{L}_{A,b}$ and $\bar{L}_{O,b}$ (masking invalid or redundant action steps while retaining context).
We compare five SFT objectives over identical token streams for observation weight $\lambda \ge 0$:
{\small\begin{equation*}
\begin{array}{@{}l@{\;\,}l@{}}
  L_{\mathrm{act}} = \bar{L}_{A,b} & \text{(Action-Only)}, \\[2pt]
  L_{\mathrm{pool}}(\lambda) = \dfrac{n_A\bar{L}_{A,b} + \lambda n_O\bar{L}_{O,b}}{n_A + \lambda n_O} & \text{(Global Pooled)}, \\[7pt]
  L_{\mathrm{mean}}(\lambda) = \bar{L}_{A,b} + \lambda\bar{L}_{O,b} & \text{(Separate Mean)}, \\[2pt]
  L_{\mathrm{norm}} = \tfrac{1}{2}(\bar{L}_{A,b}+\bar{L}_{O,b}) & \text{(Normalized Mean)},
\end{array}
\end{equation*}}
alongside Per-Traj Pooled, applying $L_{\mathrm{pool}}(\lambda)$ per episode before batch averaging (Eq.~1 of \citealp{zhang2026actobs}).
When anchoring is enabled, training adds $\lambda_{\mathrm{kl}}\KL(\pi_{\mathrm{ref}}\|\pi_\theta)$ on a separate action-prefix stream; we test both unanchored ($\lambda_{\mathrm{kl}}=0$) and anchored ($\lambda_{\mathrm{kl}}=0.05$) regimes.

We evaluate three benchmarks ordered by batch ratio $\gamma$: ScienceWorld ($\gamma = 4.11$; \citealp{wang2022scienceworld}), ALFWorld ($\gamma = 2.76$; \citealp{shridhar2021alfworld}), and InterCode-SQL on Spider SQLite databases ($\gamma = 1.16$; \citealp{yang2023intercode,yu2018spider}), with tails in Appendix~\ref{app:extended}.
Each benchmark trains on 648 cleaned successful trajectories from training splits: simulator-verified gold trajectories across 22 ScienceWorld families, hand-coded paths across 22 seen ALFWorld scenes, and frozen Qwen3-4B schema-inspection rollouts on Spider training databases.
This modest sample count sits in the small-data regime where single-turn studies found prompt loss beneficial~\citep{shi2024instruction}.
All training splits exclude development tasks and stay disjoint from the 20 unseen Spider sealed databases.

We fine-tune Llama-3.1-8B-Instruct~\citep{grattafiori2024llama3}, Qwen3-4B, and Qwen3-8B~\citep{yang2025qwen3} using rank-64 LoRA~\citep{hu2022lora} and AdamW~\citep{loshchilov2019adamw}.
Within every comparison block (Appendix~\ref{app:repro}), compared arms share identical initial adapters, batch order, and decoding prompts under AgentBoard ReAct templates~\citep{ma2024agentboard} or live read-only SQLite execution.
Locking adapters and batch order isolates normalization and target alignment.

Because greedy decoding amplifies compounding step mistakes, we pre-specify Mean Pass@1 (each task's mean binary success over three temperature-$0.7$ draws paired by task ID) as our unique primary endpoint.
Auxiliary metrics track greedy success, Pass@3, Pass@$k$ coverage in SQL RL, invalid actions, parse fallbacks, and reverse KL divergence.
We also run KV-verified offline world-model probes (zero logit discrepancy) pairing exact-action discrimination with observation negative log-likelihood (NLL) on non-expert GRPO rollouts.
Development $p$-values from exact McNemar and paired permutation tests are exploratory, whereas sealed inference over 1,509 tasks uses Bell--McCaffrey and Pustejovsky--Tipton CR2 standard errors, Satterthwaite degrees of freedom, and one Holm family controlling family-wise error rate (FWER)~\citep{bell2002bias,pustejovsky2018small,holm1979simple,miller2024evals}.

\section{Mechanism: Normalization and Transfer}
\label{sec:mechanism}

At $\lambda = 1$, sequence-level token pooling weights every unmasked token equally, coupling the relative action and observation coefficients directly to feedback length.
Four results and an AdamW remark (proofs in Appendix~\ref{app:proofs}; LoRA checks in Appendix~\ref{app:lora_geom}) isolate weighting, optimizer scaling, target identity, and rollout filtering.

\begin{observation}[Implicit observation weighting]
\label{obs:weighting}
For batch $b$ with $n_A, n_O > 0$ tokens, ratio $\gamma_b = n_O / n_A$, and weight $\lambda \ge 0$, global pooled cross-entropy satisfies
\begin{equation}
  L_{\mathrm{pool}}(\lambda) = c_b(\lambda)\bar{L}_{A,b} + \lambda\gamma_b c_b(\lambda)\bar{L}_{O,b},
  \label{eq:pooled_identity}
\end{equation}
where $c_b(\lambda) = (1 + \lambda\gamma_b)^{-1}$.
Relative to $\bar{L}_{A,b}$, $\bar{L}_{O,b}$ carries weight $\lambda\gamma_b$ under Global Pooled, $\lambda$ under Separate Mean, and $1$ under Normalized Mean.
External anchoring $\lambda_{\mathrm{kl}}\KL(\pi_{\mathrm{ref}}\|\pi_\theta)$ receives action-relative weight $\mu_b(\lambda) = \lambda_{\mathrm{kl}}(1+\lambda\gamma_b)$, while episode-level pooling assigns episode $i$ factor $c_i(\lambda) = (1 + \lambda\gamma_i)^{-1}$.
\end{observation}

Equation~\eqref{eq:pooled_identity} shows that Global Pooled weights ScienceWorld observations roughly fourfold above actions and inflates external KL penalties over fivefold on average.
Across episodes, per-trajectory pooling reduces action coefficients over twelvefold at the 99th percentile and over twentyfold at the longest episode (Appendix~\ref{app:extended}).
Separating loss scaling from gradient competition clarifies when this reweighting hurts AdamW training.

\begin{lemma}[Linear scaling and KL anchoring]
\label{lem:budget}
Consider a separable quadratic action mode with curvature $h > 0$, nonzero target $u \neq 0$, initialization $x_0 = 0$, anchor stiffness $k \ge 0$, and constant observation loss across $x$.
Under fixed $c = c_b(\lambda) \in (0, 1]$ and step size $0 < \eta(h + \lambda_{\mathrm{kl}}k) \le 1$, lowering $c$ raises finite-step error $|u - x_T|$ even when $\lambda_{\mathrm{kl}} = 0$, and shifts the regularized optimum toward $0$ whenever $\lambda_{\mathrm{kl}} k > 0$.
\end{lemma}

\begin{remark}[AdamW invariance and shared-coordinate interference]
\label{rem:adamw}
Under AdamW, scaling the entire objective by a constant $c > 0$ cancels out of adaptive steps when numerical $\epsilon$ is negligible and no gradient clipping occurs, while decoupled weight decay ignores loss scale.
Uniform scalar attenuation alone therefore cannot explain unanchored AdamW degradation.
Instead, pooling alters optimization through both relative task weighting (scaling the observation-to-action ratio by $\lambda\gamma_b$) and optimizer dynamics.
Batch-varying ratios ($\gamma_b \in [1.12, 6.95]$ in ScienceWorld) desynchronize second moments, and our diagnostics suggest that near-orthogonal observation gradients ($\cos \approx 0$) can inflate shared RMS denominators on overlapping coordinates.
When late action cross-entropy stays above a learning-rate-insensitive floor, these effects can shrink effective action updates.
\end{remark}

Remark~\ref{rem:adamw} connects single-turn prompt tuning~\citep{shi2024instruction,huerta2024prompt} to multi-turn agent failure via gradient interference~\citep{chen2018gradnorm,yu2020pcgrad}.
In our experiments (\S\ref{sec:exp_norm}), domains above that floor degrade under pooling, whereas saturated domains tolerate heavy observation weights.

At fixed scalar action weights, retained observation content still shapes shared parameter updates.

\begin{lemma}[Prefix conditioning and matched targets]
\label{lem:targets}
An environment observation can restate the preceding action verbatim or describe its causal environment consequences.
Under a teacher-forced prefix from a reference model $\pi_{\mathrm{ref}}$, counterfactual action contrasts detect action echoes yet can collapse to zero on causal consequences.
By contrast, token surprisal, the negative log-probability of an observation token under $\pi_{\mathrm{ref}}$ conditioned on the prior history and tokens, avoids prefix collapse yet also amplifies incidental noise.
Moreover, whenever a batch fixes the number of action tokens $n_A$ and retained observation tokens $n_O$, changing which observation tokens are selected leaves the pooled action coefficient $c_b(\lambda) = n_A / (n_A + \lambda n_O)$ invariant.
\end{lemma}

Downstream online RL under fixed rollout budgets also interacts with starting pass rates through group filtering.

\begin{proposition}[Rollout budgets and GRPO transfer]
\label{prop:rl}
Under on-policy GRPO with $K \ge 2$ i.i.d.\ binary rollouts per task $x$ (each succeeding with probability $p_x \in [0, 1]$) retained if and only if mixed ($0 < \sum_i r_i < K$), the task retention probability is
\begin{equation*}
  q_x = 1 - p_x^K - (1-p_x)^K,
\end{equation*}
with mean $q = \E[q_x] > 0$.
Conditioned on retained minibatches, dividing by the count of kept groups cancels any uniform global factor $q$.
However, because $q_x$ peaks at $p_x = 0.5$ and drops toward $0$ or $1$, varying retention reshapes per-task weights and changes the number of optimizer updates taken per rollout budget.
\end{proposition}

Similar filtering and normalization effects arise in reasoning RL~\citep{liu2025drgrpo,yu2025dapo}.
Because different SFT starting policies generate different numbers of mixed-reward groups and optimizer steps per rollout budget, downstream RL audits should track starting gaps, endpoints, KL drift, and syntax legality jointly.

\section{Empirical Analysis on Development Sets}
\label{sec:experiments}

All analyses below use non-sealed 200-task development suites (ScienceWorld-200, ALFWorld-200, and InterCode-SQL-200), where reported $p$-values are exploratory paired diagnostics.

\subsection{Loss Normalization and Budget Boundaries}
\label{sec:exp_norm}

Across anchored seeds and domains, pooled cross-entropy degrades long-observation control (Table~\ref{tab:main_norm}, top).
On ScienceWorld across three paired seeds, Global Pooled trails Action-Only by nearly 19 percentage points in Mean Pass@1, while Separate Mean recovers strongly over pooling on every seed.
ALFWorld replicates this cross-seed gap: pooling drops over 12 percentage points across two seeds, and Separate Mean recovers strongly.
In our ScienceWorld weight sweep (Figure~\ref{fig:mechanism}a; values in Appendix~\ref{app:extended}), lowering observation weight raises Mean Pass@1 monotonically and cuts late action CE, while observation KL stays narrow across positive weights ($\lambda > 0$).
Matching ScienceWorld's effective observation weight in InterCode-SQL leaves SQL execution intact, showing that a high observation-to-action ratio alone does not guarantee degradation.

\begin{table*}[t]
  \centering
  \scriptsize
  \setlength{\tabcolsep}{3.5pt}
  \begin{tabular}{@{}lccccccc@{}}
    \toprule
    \textbf{Setting / Objective} & \textbf{Coeff.\ (A/O)} & \textbf{Mean P@1\,$\uparrow$} & \textbf{Greedy\,$\uparrow$} & \textbf{Pass@3\,$\uparrow$} & \textbf{Inv.\,(G)\,$\downarrow$} & \textbf{Last-20 $\mathrm{CE}_{\mathrm{act}}\,\downarrow$} & \textbf{$\mathrm{ObsKL}$} \\
    \midrule
    \multicolumn{8}{@{}l}{\emph{Panel A: Cross-seed ScienceWorld ($\gamma=4.11$, $\lambda_{\mathrm{kl}}=0.05$, 3 seeds, mean $\pm$ SD) \& ALFWorld ($\gamma=2.76$, Seed 1; Seed 2 in caption)}} \\
    SW Action-Only (3-seed) & $1.00 / 0.00$ & \textbf{42.39 $\pm$ 0.26} & 41.50 $\pm$ 4.44 & \textbf{59.67 $\pm$ 0.58} & 27.55$^\star$ & 0.0524$^\star$ & 0.102$^\star$ \\
    SW Separate Mean (3-seed) & $1.00 / 1.00$ & 39.72 $\pm$ 3.47 & \textbf{41.83 $\pm$ 4.51} & 56.00 $\pm$ 3.00 & 29.14$^\star$ & -- & 0.481$^\star$ \\
    SW Global Pooled (3-seed) & $0.20 / 0.80$ & 23.72 $\pm$ 0.48 & 26.67 $\pm$ 3.06 & 43.50 $\pm$ 0.87 & 35.72$^\star$ & 0.1327$^\star$ & 0.484$^\star$ \\
    ALF Action-Only ($\lambda_{\mathrm{kl}}=0.05$) & $1.00 / 0.00$ & \textbf{81.17} & \textbf{78.00} & \textbf{92.50} & \textbf{2.63} & 0.0523 & 0.122 \\
    ALF Separate Mean ($\lambda_{\mathrm{kl}}=0.05$) & $1.00 / 1.00$ & 78.67 & 72.50 & 89.50 & 5.23 & -- & 0.356 \\
    ALF Global Pooled ($\lambda_{\mathrm{kl}}=0.05$) & $0.27 / 0.73$ & 69.17 & 71.50 & 90.50 & 6.60 & 0.0839 & 0.356 \\
    ALF Shuffled Pooled ($\lambda_{\mathrm{kl}}=0.05$) & $0.27 / 0.73$ & 70.17 & 68.50 & 89.50 & 4.02 & -- & 0.878 \\
    \midrule
    \multicolumn{8}{@{}l}{\emph{Panel B: ScienceWorld unanchored five-arm decomposition ($\lambda_{\mathrm{kl}}=0.0$, identical LoRA init, $\mathrm{lr}=2\times 10^{-5}$, 1 seed)}} \\
    Action-Only ($\bar{L}_A$) & $1.00 / 0.00$ & \textbf{41.33} & 38.00 & 54.00 & \textbf{25.63} & 0.0369 & 0.172 \\
    Normalized Mean ($\tfrac{1}{2}\bar{L}_A+\tfrac{1}{2}\bar{L}_O$) & $0.50 / 0.50$ & 40.50 & \textbf{38.50} & \textbf{56.00} & 30.84 & \textbf{0.0338} & 0.497 \\
    Separate Mean ($\bar{L}_A+\bar{L}_O$) & $1.00 / 1.00$ & 35.50 & 37.00 & 52.50 & 33.63 & 0.0343 & 0.498 \\
    Global Pooled ($L_{\mathrm{pool}}(1)$) & $0.20 / 0.80$ & 28.17 & 31.50 & 44.00 & 32.49 & 0.0431 & 0.514 \\
    Per-Traj Pooled ($L_{\mathrm{pool}}^{\mathrm{traj}}(1)$) & per-episode & 23.33 & 22.50 & 38.00 & 34.95 & 0.0561 & 0.514 \\
    \bottomrule
  \end{tabular}
  \caption{\textbf{Pooled denominators degrade long-observation agents across seeds, whereas decoupled token means restore execution.} ScienceWorld-200 (SW) and ALFWorld-200 (ALF) percentages under Llama-3.1-8B ($\lambda_{\mathrm{kl}}=0.05$, $\mathrm{lr}=2\times 10^{-5}$ in Panel A; mean $\pm$ SD). Columns report Mean Pass@1, greedy success, Pass@3, greedy invalid rate (Inv.\,(G)), final-20-step action CE (Last-20 $\mathrm{CE}_{\mathrm{act}}$), and observation KL ($\mathrm{ObsKL}$). $^\star$Seed-1 diagnostics; SW means average three seeds ($p_{\mathrm{perm}}=10^{-4}$ per seed vs.\ Pooled), and ALF Seed-2 replicates pooling drop ($81.67\%$ vs.\ $68.83\%$, $-12.84$~pp, $p_{\mathrm{perm}}=10^{-4}$; ``--'' unlogged). In Panel B ($\lambda_{\mathrm{kl}}=0$), Normalized Mean shows no detectable gap from Action-Only ($p_{\mathrm{perm}}=0.7295$) and beats Global Pooled ($+12.33$~pp, $p_{\mathrm{perm}}=10^{-4}$).}
  \label{tab:main_norm}
\end{table*}

Removing KL anchoring ($\lambda_{\mathrm{kl}}=0$) isolates relative weighting from regularization scale (Table~\ref{tab:main_norm}, bottom).
Unanchored Global Pooled still trails Action-Only, and per-trajectory pooling worsens performance further by underweighting long trajectories.
Decoupling the two token averages restores performance over pooling on this seed, showing no statistically detectable gap between Normalized Mean and Action-Only.
As Remark~\ref{rem:adamw} notes, Normalized Mean equals half of Separate Mean, yielding nearly identical unanchored AdamW updates when $\epsilon$ is negligible and gradient clipping is inactive.
Their single-seed difference is comparable to cross-seed variance, while normalizing cross-entropy weights to sum to $1$ preserves a consistent CE-to-KL scale under anchoring.

\begin{table*}[t]
  \centering
  \scriptsize
  \setlength{\tabcolsep}{5.0pt}
  \begin{tabular}{@{}llllcc@{}}
    \toprule
    \textbf{Benchmark} & \textbf{Backbone} & \textbf{Objective} & \textbf{Training Setting} & \textbf{Mean P@1\,$\uparrow$} & \textbf{Last-20 $\mathrm{CE}_{\mathrm{act}}\,\downarrow$} \\
    \midrule
    ScienceWorld & Llama-3.1-8B-Instruct & Action-Only & $\lambda_{\mathrm{kl}}=0,\ \mathrm{lr}=10^{-4}$ & \textbf{50.00} & \textbf{0.0256} \\
    ScienceWorld & Llama-3.1-8B-Instruct & Separate Mean & $\lambda_{\mathrm{kl}}=0,\ \mathrm{lr}=10^{-4}$ & 45.33 & 0.0265 \\
    ScienceWorld & Llama-3.1-8B-Instruct & Normalized Mean & $\lambda_{\mathrm{kl}}=0,\ \mathrm{lr}=10^{-4}$ & 42.67 & 0.0263 \\
    ScienceWorld & Llama-3.1-8B-Instruct & Global Pooled & $\lambda_{\mathrm{kl}}=0,\ \mathrm{lr}=10^{-4}$ & 41.33 & 0.0305 \\
    \midrule
    InterCode-SQL & Qwen3-4B & Action-Only & $\lambda_{\mathrm{kl}}=0,\ \mathrm{lr}=2\times 10^{-5}$ & 61.83 & \textbf{0.0195} \\
    InterCode-SQL & Qwen3-4B & Separate Mean & $\lambda_{\mathrm{kl}}=0,\ \mathrm{lr}=2\times 10^{-5}$ & \textbf{64.00} & 0.0259 \\
    InterCode-SQL & Qwen3-4B & Global Pooled & $\lambda_{\mathrm{kl}}=0,\ \mathrm{lr}=2\times 10^{-5}$ & 61.67 & 0.0279 \\
    \midrule
    ScienceWorld & Qwen3-8B & Action-Only & $\lambda_{\mathrm{kl}}=0.05,\ \mathrm{lr}=2\times 10^{-5}$ & \textbf{34.83} & \textbf{0.0465} \\
    ScienceWorld & Qwen3-8B & Global Pooled & $\lambda_{\mathrm{kl}}=0.05,\ \mathrm{lr}=2\times 10^{-5}$ & 26.83 & 0.0706 \\
    \addlinespace[2.5pt]
    ScienceWorld & Qwen3-4B & Action-Only & Aligned, $\lambda_{\mathrm{kl}}=0,\ \mathrm{lr}=2\times 10^{-5}$ & 24.50 & 0.0498 \\
    ScienceWorld & Qwen3-4B & Separate Mean & Aligned, $\lambda_{\mathrm{kl}}=0,\ \mathrm{lr}=2\times 10^{-5}$ & \textbf{33.00} & \textbf{0.0475} \\
    ScienceWorld & Qwen3-4B & Global Pooled & Aligned, $\lambda_{\mathrm{kl}}=0,\ \mathrm{lr}=2\times 10^{-5}$ & 28.50 & 0.0641 \\
    \bottomrule
  \end{tabular}
  \caption{\textbf{Learning-rate budget and backbone comparisons.} Raising ScienceWorld $\mathrm{lr}=10^{-4}$ narrows objective gaps with Action-Only ahead; lowering SQL $\mathrm{lr}=2\times 10^{-5}$ keeps action CE saturated ($0.020$--$0.028$). Global Pooled trails Action-Only on Qwen3-8B (Pass@3 $-13.5$~pp, $p=4.6\times 10^{-4}$) and trails Separate Mean on aligned Qwen3-4B.}
  \label{tab:budget_backbone}
\end{table*}

Bidirectional learning-rate sweeps and cross-backbone tests expose the role of the learning-rate regime (Table~\ref{tab:budget_backbone}, Figure~\ref{fig:mechanism}b).
Raising ScienceWorld learning rates fivefold improves all unanchored arms and narrows gaps, yet Action-Only still leads cleanly while Normalized Mean sits only slightly above Global Pooled.
Cutting the InterCode-SQL learning rate tenfold leaves all objectives clustered in success and saturated in action cross-entropy.
Extending evaluation to Qwen3-8B replicates the ScienceWorld pooling shortfall alongside elevated action cross-entropy.
On smaller Qwen3-4B, omitting the inference reasoning closing tag causes severe early-stop parse fallbacks (Appendix~\ref{app:forensics}).
Restoring chat-template alignment removes all parse fallbacks and yields a nuanced ranking: Separate Mean outperforms Action-Only, while Global Pooled edges above this weak Action-Only baseline even as Separate Mean leads pooling cleanly.

\begin{figure*}[t]
  \centering
  \includegraphics[width=\textwidth]{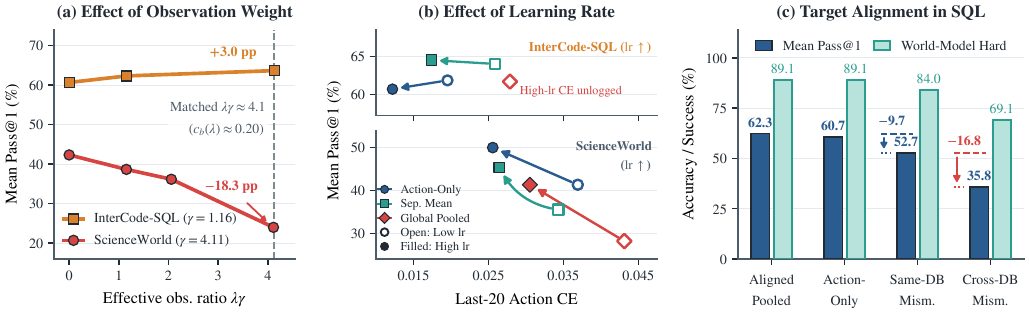}
  \caption{\textbf{Weighting, learning rate, and target alignment drive cross-domain divergence.} (a) Matching $\lambda\gamma \approx 4.1$ degrades ScienceWorld (Seed~1, $-18.3$~pp) while leaving SQL intact. (b) Split SQL (top) and ScienceWorld (bottom) learning-rate sweeps vs.\ Last-20 action CE (open: low lr; filled: high lr; SQL Pooled $2\times 10^{-4}$ $\mathrm{CE}_{\mathrm{act}}$ unlogged; Normalized Mean in Table~\ref{tab:budget_backbone}). (c) Relative to Aligned Pooled, Same-DB mismatch drops Mean Pass@1 by $9.7$~pp, and Cross-DB mismatch drops a further $16.8$~pp relative to Same-DB mismatch.}
  \label{fig:mechanism}
\end{figure*}

\subsection{Observation Alignment and World-Model Probes}
\label{sec:exp_targets}

Target identity and alignment inside observations govern closed-loop execution independently of scalar weights (Lemma~\ref{lem:targets}).
Because random shuffling on SQL pairs nearly all observations from foreign databases, standard mismatch mixes semantic incoherence with corrupted schema cues.
Enforcing strictly same-database hard mismatches separates genuine execution-alignment loss from the larger cross-database schema drop (Table~\ref{tab:targets_wm}, Figure~\ref{fig:mechanism}c; purity in Appendix~\ref{app:extended}, trajectory contrast in Appendix~\ref{app:qualitative}).
On ScienceWorld and ALFWorld, random mismatch adds negligible penalty beyond pooling, leaving aligned and shuffled arms similarly depressed.

Following selective token supervision~\citep{lin2024rho1}, retaining an equal count of low-, random-, or high-surprisal observation tokens per batch isolates target content while fixing $c_b = 0.4997$ (Table~\ref{tab:targets_wm}, bottom).
Across low-, random-, and high-surprisal quarters on a single seed, Mean Pass@1 varies modestly, while the initial observation-to-action gradient ratio rises over fortyfold along near-orthogonal directions.
Consistent with shared second-moment scaling in Remark~\ref{rem:adamw}, predicting high-surprisal tokens improves exact-action world-model accuracy while raising non-expert error NLL and pushing up greedy invalid actions monotonically.
Offline probes confirm this divergence between offline prediction and closed-loop control: same-database mismatch keeps high SQL template accuracy despite weak execution, and ScienceWorld Global Pooled improves consequence discrimination while control drops.

\begin{table*}[t]
  \centering
  \scriptsize
  \setlength{\tabcolsep}{4pt}
  \begin{tabular}{@{}lcccccc@{}}
    \toprule
    \multicolumn{7}{@{}l}{\emph{Panel A: InterCode-SQL 5-arm policy vs.\ KV-verified world-model probe ($N=450$ pairs; non-expert GRPO rollout observations $N=400$)}} \\
    \textbf{SQL Arm} & \textbf{Mean P@1\,$\uparrow$} & \textbf{Greedy\,$\uparrow$} & \textbf{WM Rand\,$\uparrow$} & \textbf{WM Hard\,$\uparrow$} & \textbf{Norm.\ NLL\,$\downarrow$} & \textbf{SQL Err NLL\,$\downarrow$} \\
    \midrule
    Frozen Base (Qwen3-4B) & 57.67 & 57.50 & 77.11 & 88.00 & 1.0894 & 1.8560 \\
    Action-Only & 60.67 & 60.00 & 77.33 & \textbf{89.11} & 0.7018 & 0.8755 \\
    Aligned Pooled ($L_{\mathrm{pool}}$) & \textbf{62.33} & \textbf{66.00} & \textbf{81.56} & \textbf{89.11} & \textbf{0.1044} & \textbf{0.1986} \\
    Same-DB Mismatch & 52.67 & 50.50 & 69.33 & 84.00 & 0.2177 & 0.3539 \\
    Cross-DB Mismatch & 35.83 & 34.00 & 62.44 & 69.11 & 0.2213 & 0.3777 \\
    \midrule
    \multicolumn{7}{@{}l}{\emph{Panel B: ScienceWorld matched-count surprisal selection ($c_b=0.4997$, $\lambda_{\mathrm{kl}}=0.05$, exact-action WM $N=400$)}} \\
    \textbf{Target Selection (Mean Surprisal)} & \textbf{Mean P@1\,$\uparrow$} & \textbf{Greedy Inv.\,$\downarrow$} & \textbf{Exact WM\,$\uparrow$} & \textbf{Step-0 $\|g_O\|/\|g_A\|$} & \textbf{Norm.\ NLL\,$\downarrow$} & \textbf{Err NLL\,$\downarrow$} \\
    \midrule
    Low-Surprisal ($0.009$) & 40.50 & \textbf{21.28} & 80.75 & 0.0082 & 0.6097 & \textbf{0.7837} \\
    Random ($0.961$) & \textbf{41.00} & 26.93 & 83.25 & 0.2366 & \textbf{0.4001} & 0.8423 \\
    High-Surprisal ($1.702$) & 38.83 & 32.17 & \textbf{84.00} & 0.3473 & 0.4066 & 0.8971 \\
    \bottomrule
  \end{tabular}
  \caption{\textbf{Target misalignment and high-surprisal feedback degrade control or legality at fixed action weights.} Relative to Aligned Pooled, Same-DB Mismatch reduces execution by $9.66$~pp ($p_{\mathrm{perm}}=3\times 10^{-4}$), and Cross-DB Mismatch drops a further $16.84$~pp relative to Same-DB Mismatch ($p_{\mathrm{perm}}=10^{-4}$) across random-negative (WM Rand), hard-negative (WM Hard), and exact-action (Exact WM) probes plus normal/error rollout NLL. Raising surprisal amplifies Step-0 gradient ratio $42.35\times$, cuts verbatim copies ($99.4\% \to 81.0\%$), and adds $+10.89$~pp invalid actions.}
  \label{tab:targets_wm}
\end{table*}

\begin{figure*}[t]
  \centering
  \includegraphics[width=\textwidth]{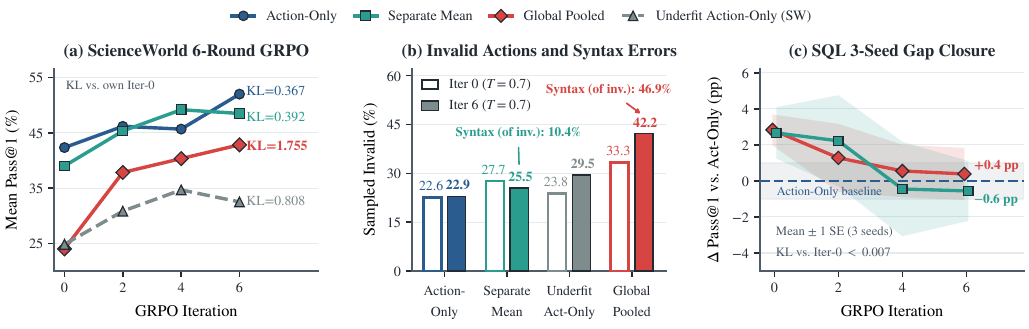}
  \caption{\textbf{Online GRPO preserves ScienceWorld drift and syntax gaps while clustering tightly on InterCode-SQL.} (a) On Seed~1, Global Pooled finishes below Action-Only and Separate Mean despite extra steps, retaining $4.78\times$ Action-Only KL drift and $2.17\times$ Underfit Action-Only drift. (b) Bars show the fraction of sampled actions that are invalid; annotations show the fraction of invalid actions with syntax errors at Iteration~6 ($46.9\%$ vs.\ $10.4\%$). (c) Paired 3-seed SQL differences ($\Delta$ Mean Pass@1 vs.\ Action-Only, mean $\pm$ 1~SE) close within $0.94$~pp at low KL ($<0.007$ vs.\ own Iter-0; absolutes and Pass@16 in Table~\ref{tab:rl}).}
  \label{fig:rl}
\end{figure*}

\subsection{Online Reinforcement Learning Boundaries}
\label{sec:exp_rl}

Six rounds of online GRPO on disjoint training pools expose distinct domain boundaries (Table~\ref{tab:rl}, Figure~\ref{fig:rl}).
Consistent with Proposition~\ref{prop:rl}, weaker Global Pooled initialization on ScienceWorld produces more mixed-reward batches and takes extra optimizer steps under equal rollout budgets, yet still ends below Action-Only and Separate Mean on this seed.
Global Pooled also keeps heavy KL drift relative to its own starting policy and suffers severe malformed-syntax collapse during sampling (Appendix~\ref{app:qualitative}), echoing multi-turn agent RL instability~\citep{wang2025ragen}.
A start-matched Underfit Action-Only arm (SFT step~60) separates low initial accuracy from objective-specific instability. It incurs less than half the KL drift and far fewer invalid actions while keeping higher greedy success, whereas Global Pooled achieves higher sampled Mean Pass@1 and Pass@3.

\begin{table*}[t]
  \centering
  \scriptsize
  \setlength{\tabcolsep}{2.4pt}
  \begin{tabular}{@{}llccccccc@{}}
    \toprule
    \textbf{Domain / Cohort} & \textbf{SFT Initialization} & \textbf{It0 P@1} & \textbf{It6 P@1\,$\uparrow$} & \textbf{It6 G\,$\uparrow$} & \textbf{P@3 / P@16\,$\uparrow$} & \textbf{Steps} & \textbf{${\KL}_{\mathrm{init}}\,\downarrow$} & \textbf{Inv.\,($T{=}0.7$)\,$\downarrow$} \\
    \midrule
    SW (Seed 1, 4-arm) & Action-Only & \textbf{42.33} & \textbf{52.00} & \textbf{50.50} & \textbf{69.00} / -- & 185 & \textbf{0.367} & \textbf{22.94} \\
    SW (Seed 1, 4-arm) & Separate Mean & 39.00 & 48.50 & 47.50 & 68.00 / -- & 189 & 0.392 & 25.51 \\
    SW (Seed 1, 4-arm) & Underfit Action-Only & 24.83 & 32.50 & 39.00 & 52.00 / -- & 201 & 0.808 & 29.51 \\
    SW (Seed 1, 4-arm) & Global Pooled & 24.00 & 42.83 & 37.50 & 62.00 / -- & 217 & 1.755 & 42.17 \\
    \midrule
    SQL (Mean, 3 seeds) & Action-Only & 61.89 & 69.72 & 70.00 & -- / 84.17 & 61--65 & 0.0066 & -- \\
    SQL (Mean, 3 seeds) & Global Pooled & \textbf{64.72} & \textbf{70.11} & 70.33 & -- / 84.33 & 61--65 & 0.0068 & -- \\
    SQL (Mean, 3 seeds) & Separate Mean & 64.56 & 69.17 & \textbf{70.67} & -- / \textbf{85.67} & 61--65 & \textbf{0.0057} & -- \\
    \midrule
    \multicolumn{9}{@{}l}{\emph{SQL paired seeds (1/2/3 Mean P@1): Action-Only $69.50/69.67/70.00$; Global Pooled $67.33/72.50/70.50$; Separate Mean $71.50/66.00/70.00$.}} \\
    \bottomrule
  \end{tabular}
  \caption{\textbf{Six-round GRPO exposes ScienceWorld syntax deficits alongside tight InterCode-SQL clustering.} Iterations 0 and 6 (It0, It6) report Mean Pass@1, greedy success (G), Pass@3 (SW), 16-sample Pass@16 (SQL), steps, and Iteration-6 KL from each arm's own Iteration-0 policy (${\KL}_{\mathrm{init}}$); ``--'' indicates not applicable or unlogged. Underfit Action-Only stops at step 60; SQL means lie within $0.94$~pp ($<0.007$ KL).}
  \label{tab:rl}
\end{table*}

Across three paired seeds on InterCode-SQL (Table~\ref{tab:rl}, bottom; Figure~\ref{fig:rl}c), joint supervision holds an initial lead over Action-Only at Iteration~0.
Over six GRPO rounds, Action-Only closes that starting gap so all three arm means cluster within one percentage point at minimal KL drift, while individual seeds flip final rank.
In these exploratory cohorts, online exploration erases initial SFT differences in saturated SQL without repairing pooling-induced syntax instability on ScienceWorld.

\section{Pre-Registered Sealed Evaluation}
\label{sec:confirmatory}

To rule out selection bias, we froze all checkpoints and analysis scripts before one-shot inference across 1,509 disjoint sealed tasks and registered an embargoed OSF protocol beforehand (Table~\ref{tab:sealed}; \citealp{vanmiltenburg2021prereg}).
Split audits confirm zero trial or SQLite database overlap across 30 ScienceWorld themes, 6 ALFWorld types (official split reusing 76 seen scenes across distinct trials), and 20 unseen Spider databases.

\begin{table*}[t]
  \centering
  \scriptsize
  \setlength{\tabcolsep}{2.2pt}
  \begin{tabular}{@{}llllcccc@{}}
    \toprule
    \textbf{ID} & \textbf{Confirmatory Comparison} & \textbf{Sealed Suite ($N$, Clusters)} & \textbf{Mean P@1 Arms\,$\uparrow$} & \textbf{$\hat{\theta}$ (pp)} & \textbf{CR2 95\% CI} & \textbf{$\nu_{\mathrm{Satt}}$} & \textbf{$p_{\mathrm{raw}}$ / $p_{\mathrm{Holm}}$} \\
    \midrule
    H1 & Action-Only vs.\ Global Pooled (3-seed) & ScienceWorld (261, 30 themes) & 33.21\% vs.\ 19.16\% & $+$14.05 & [$+$5.72, $+$22.38] & 28.68 & 0.0018 / \textbf{0.0070} \\
    H2 & Normalized Mean vs.\ Global Pooled & ScienceWorld (261, 30 themes) & 30.27\% vs.\ 22.61\% & $+$7.66 & [$+$0.77, $+$14.55] & 28.68 & 0.0305 / 0.0609 \\
    H3 & Action-Only vs.\ Global Pooled & ALFWorld (214, 6 types) & 81.31\% vs.\ 72.59\% & $+$8.72 & [$-$0.39, $+$17.84] & 4.57 & 0.0569 / 0.0609 \\
    H4 & Aligned Pooled vs.\ Same-DB Mismatch & Spider Dev (1,034, 20 DBs) & 57.35\% vs.\ 52.87\% & $+$4.48 & [$+$1.90, $+$7.06] & 14.07 & 0.0023 / \textbf{0.0070} \\
    \midrule
    H5 & Online GRPO Iter-6: Separate Mean vs.\ Pooled & ScienceWorld (261, 30 themes) & 39.46\% vs.\ 34.61\% & $+$4.85 & [$-$1.90, $+$11.60] & 28.68 & 0.1521 / sec. \\
    \bottomrule
  \end{tabular}
  \caption{\textbf{Pre-registered confirmatory sealed evaluation matrix across 1,509 frozen tasks.} All 15,318 planned binary outcomes completed after OSF freezing with zero missing runs (112 seen, 149 unseen SW tasks; 80 seen, 134 unseen ALF tasks; 1,034 unseen Spider queries). Estimates report $A - B$ in pp via CR2 cluster-robust $t$-tests ($\nu_{\mathrm{Satt}}$ df); bold values clear Holm FWER $0.05$ across H1--H4, while H5 is secondary.}
  \label{tab:sealed}
\end{table*}

Our confirmatory family applies two-sided CR2 $t$-tests to four pre-specified Mean Pass@1 contrasts (H1--H4) under Holm's step-down rule at family-wise error rate $0.05$~\citep{holm1979simple}, reporting pointwise 95\% confidence intervals alongside unadjusted secondary contrast H5.
Cluster-stratified inference applies Bell--McCaffrey and Pustejovsky--Tipton CR2 covariance with Satterthwaite degrees of freedom~\citep{bell2002bias,pustejovsky2018small,miller2024evals}.
Because H2--H4 each use one training seed, their intervals reflect cluster uncertainty conditional on frozen weights rather than retraining variance (shrinkage and power bounds in Appendix~\ref{app:osf}).
Across 15,318 complete binary outcomes (Table~\ref{tab:sealed}), both multi-seed ScienceWorld pooling degradation (H1) and unseen-database SQL alignment (H4) clear strict Holm correction, with Action-Only outperforming Global Pooled on seen and unseen variations across all three H1 seeds.

The remaining three contrasts match the predicted direction without clearing thresholds; H1, H2, and H5 share the 261-task ScienceWorld panel and are not independent replications.
In H2, unanchored Normalized Mean reaches nominal two-sided significance and leads on unseen variations, yet does not clear Holm correction.
In H3, ALFWorld Action-Only finishes ahead of Global Pooled with fewer invalid actions, though six task-type clusters limit Satterthwaite degrees of freedom and render the Holm test inconclusive.
Secondary GRPO contrast H5 yields no detectable pass-rate difference between Separate Mean and Global Pooled, even though invalid actions remain far lower under Separate Mean.

\section{Related Work}
\label{sec:related}

Keeping loss on context tokens stems from single-turn instruction tuning~\citep{shi2024instruction,huerta2024prompt}, where prompt cross-entropy proves benign when answers are brief or data is limited, alongside selective token weighting in pretraining~\citep{lin2024rho1}.
In multi-task learning, mismatched loss scales and orthogonal gradients distort adaptive steps~\citep{chen2018gradnorm,kendall2018uncertainty,yu2020pcgrad}, yet sequence-level token pooling remains widespread in LLM fine-tuning toolkits~\citep{yu2025dapo}.
We show that pooling harms control when long observations coincide with unsaturated action CE, and analyze gradient reweighting and shared AdamW second moments as candidate mechanisms.

Multi-turn agent pipelines diverge across behavioral cloning and explicit or implicit dynamics modeling.
Behavioral cloning and trajectory methods supervise actions alone over curated or explored rollouts~\citep{yao2023react,chen2023fireact,zeng2024agenttuning,yin2024lumos,song2024eto,xi2025agentgym,Guided}, while explicit model-based planners train separate world simulators or preference judges for lookahead~\citep{hao2023rap,wang2024simulators,gu2025webdreamer,chae2025wma,wang2025d2po}.
Across concise SQL execution~\citep{yang2023intercode,rethinking-t2sql} and verbose interactive suites~\citep{wang2022scienceworld,shridhar2021alfworld,ma2024agentboard}, recent implicit world-modeling work predicts observations directly inside policy weights~\citep{zhang2026actobs,zhang2026early,li2026word2world}.

Our findings reconcile two seemingly conflicting results under multi-turn RL~\citep{shao2024deepseekmath,liu2025drgrpo,wang2025ragen,feng2025gigpo}.
\citet{zhang2026actobs} report GRPO gains in lower-verbosity coding suites and warn that Action-Only worsens observation prediction.
Across all six audited runs (Appendix~\ref{app:extended}), however, Action-Only lowers observation NLL below the base model, while verbose ScienceWorld pooling harms SFT and GRPO.
Similarly, \citet{zhang2026early} use a two-stage curriculum modeling non-expert transitions before imitation, avoiding single-stage gradient competition.
Our study defines the normalization and alignment boundaries of single-stage supervision.

\section{Practical Guidance and Conclusion}
\label{sec:conclusion}

\paragraph{Practical guidance.}
When closed-loop task success is the primary goal on capable backbones, Action-Only should serve as the default baseline because joint supervision did not exceed it on Llama-3.1-8B-Instruct.
Add observation supervision when dynamics prediction or world-model probing is needed, or when weaker backbones such as aligned Qwen3-4B benefit on development checks.
In those cases, decouple action and observation means at $1{:}1$ (normalizing CE weights to sum to $1$ under anchoring), verify target alignment and chat-template parity, and track RL drift and syntax legality.

\paragraph{Conclusion.}
We studied how loss normalization and observation alignment govern multi-turn agent policies across SFT and online RL.
Across analytical bounds, gradient diagnostics, development ablations, and 1,509 sealed tasks, we confirmed that global pooling degrades ScienceWorld control and target misalignment degrades unseen SQL execution.
Development ablations further show that decoupling token means removes length bias and mitigates pooling degradation while preserving world-model learning.

\section*{Limitations}
\phantomsection\label{sec:limitations}

Our training ablations study 4B and 8B open-weight models adapted with rank-64 LoRA on 648 successful trajectories per benchmark; effect sizes may shift under full fine-tuning, larger scales, richer trajectory pools, or multimodal environments.
In addition, InterCode-SQL uses Qwen3-4B whereas our primary text benchmarks use Llama-3.1-8B-Instruct, partially coupling domain and backbone.
Confirmatory contrasts H2, H3, and H4 each evaluate a single training seed, so their CR2 intervals capture cluster uncertainty conditional on frozen checkpoints rather than retraining variance, and ALFWorld includes only six task-type clusters.
Finally, Lemma~\ref{lem:budget} models gradient descent on a separable quadratic block, our diagnostics do not isolate AdamW second-moment causality directly, and equal-weight decoupled means mitigate pooling collapse without outperforming Action-Only on pure closed-loop execution.

\bibliography{custom}

\appendix
\section{Global Notation and Theoretical Proofs}
\label{app:proofs}

Table~\ref{tab:app_notation} unifies every mathematical symbol used across the main text and appendices without overloading notation across sections.

\begin{table*}[t]
  \centering
  \scriptsize
  \setlength{\tabcolsep}{3.5pt}
  \begin{tabular}{@{}lll@{}}
    \toprule
    \textbf{Symbol} & \textbf{Meaning} & \textbf{First Introduced / Scope} \\
    \midrule
    $A_b, O_b$; $n_A, n_O$ & Retained shifted action and observation token sets and cardinalities in batch $b$ & \S\ref{sec:setup}, Obs.~\ref{obs:weighting} \\
    $\bar{L}_{A,b}, \bar{L}_{O,b}$ & Mean cross-entropy losses over $A_b$ and $O_b$ & \S\ref{sec:setup}, Obs.~\ref{obs:weighting} \\
    $\gamma_b, \gamma_i$ & Observation-to-action token ratio $n_O / n_A$ (per batch $b$ or per episode $i$) & \S\ref{sec:intro}--\S\ref{sec:mechanism} \\
    $\lambda \ge 0$ & Relative weight placed on observation tokens prior to reduction & \S\ref{sec:setup}, Obs.~\ref{obs:weighting} \\
    $c_b(\lambda)$ & Implicit action-CE coefficient $(1 + \lambda\gamma_b)^{-1}$ under Global Pooled & Obs.~\ref{obs:weighting}, \S\ref{sec:exp_targets} \\
    $\lambda_{\mathrm{kl}}, \mu_b(\lambda)$ & External forward-KL anchor coefficient and action-relative weight $\lambda_{\mathrm{kl}}/c_b(\lambda)$ & \S\ref{sec:setup}, Obs.~\ref{obs:weighting} \\
    $\mathrm{ObsKL}, {\KL}_{\mathrm{init}}$ & Reverse KL from base on fixed observation prefixes, and from own Iteration-0 checkpoint at RL Iteration 6 & \S\ref{sec:setup}, \S\ref{sec:exp_norm}, \S\ref{sec:exp_rl} \\
    $g_A, g_O$ & Gradients of token means $\nabla \bar{L}_{A,b}$ and $\nabla \bar{L}_{O,b}$ at shared parameters & Remark~\ref{rem:adamw} \\
    $S_t$ & Conditional surprisal $-\log \pi_{\mathrm{ref}}(o_t \mid h,a,o_{<t})$ under reference model & App.~\ref{app:proofs} \\
    $q_x, q; V_j, S_j$ & Mixed-reward group retention probability, mean rate, arm-$j$ count, and step count $\lfloor V_j/4 \rfloor$ & Prop.~\ref{prop:rl}, App.~\ref{app:proofs} \\
    $\hat{\theta}, \widehat{V}_{\mathrm{CR2}}, \nu_{\mathrm{Satt}}$ & Stratified contrast estimate, cluster-robust CR2 variance, and Satterthwaite df & \S\ref{sec:setup}, \S\ref{sec:confirmatory} \\
    \bottomrule
  \end{tabular}
  \caption{\textbf{Global notation summary.} Every symbol carries one unambiguous definition across main sections and appendices.}
  \label{tab:app_notation}
\end{table*}

\begin{proof}[Proof of Observation~\ref{obs:weighting}]
Write $n_A=|A_b|>0$ and $n_O=|O_b|>0$ with $\gamma_b=n_O/n_A$.
By definition of global-batch pooling,
\begin{align*}
  L_{\mathrm{pool}}(\lambda)
  &= \frac{n_A \bar{L}_{A,b} + \lambda n_O \bar{L}_{O,b}}{n_A + \lambda n_O} \\
  &= \frac{\bar{L}_{A,b} + \lambda\gamma_b\bar{L}_{O,b}}{1 + \lambda\gamma_b}.
\end{align*}
Setting $c_b(\lambda) = (1+\lambda\gamma_b)^{-1}$ yields $L_{\mathrm{pool}}(\lambda) = c_b(\lambda)\bar{L}_{A,b} + \lambda\gamma_b c_b(\lambda)\bar{L}_{O,b}$, so the observation-to-action coefficient ratio equals $\lambda\gamma_b$.
Separate Mean assigns coefficients $(1,\lambda)$ (ratio $\lambda$, sum $1+\lambda$), whereas Normalized Mean assigns $(1/2, 1/2)$ (ratio $1$, sum $1$).

Adding external KL regularization $\lambda_{\mathrm{kl}} R_b$ outside cross-entropy normalization gives
\begin{equation*}
  c_b(\lambda)\!\left[\bar{L}_{A,b} + \lambda\gamma_b\bar{L}_{O,b} + \frac{\lambda_{\mathrm{kl}}}{c_b(\lambda)} R_b\right],
\end{equation*}
producing action-relative anchor weight $\mu_b(\lambda)=\lambda_{\mathrm{kl}}/c_b(\lambda)$.
Under per-episode pooling, each episode $i$ receives ratio $c_i(\lambda)=(1+\lambda\gamma_i)^{-1}$.
\end{proof}

\begin{proof}[Proof of Lemma~\ref{lem:budget} and Remark~\ref{rem:adamw}]
Take one separable quadratic action mode $\tfrac{1}{2}h(x-u)^2$ with anchor penalty $\tfrac{1}{2}kx^2$ ($h>0$, nonzero target $u \neq 0$, $k\ge 0$, $x_0=0$) under fixed $c=c_b(\lambda)\in (0,1]$, constant observation loss over $x$, and step size $0 < \eta(h+\lambda_{\mathrm{kl}}k)\le 1$.
Iterating $x_{t+1} = (1-\eta(ch+\lambda_{\mathrm{kl}}k))x_t + \eta chu$ sums the geometric series to
\begin{align*}
  x_T &= \frac{h u}{h + \mu k}\left[1 - (1 - \eta(ch + \lambda_{\mathrm{kl}}k))^T\right], \\
  \mu &= \frac{\lambda_{\mathrm{kl}}}{c}.
\end{align*}
Because both $h/(h+\mu k)$ and the bracketed factor increase monotonically with $c \in (0,1]$ (even when $k=0$ or $\lambda_{\mathrm{kl}}=0$, where $x_T = u[1-(1-\eta c h)^T]$), shrinking $c$ raises finite-step error $|u-x_T|$ and shifts regularized minima toward zero whenever $\lambda_{\mathrm{kl}} k > 0$.

By contrast, for AdamW updates $m_t = c_b \tilde{m}_t$ and $v_t = c_b^2 \tilde{v}_t$ under constant scalar $c_b>0$, the coordinatewise step $-\eta \hat{m}_t / (\sqrt{\hat{v}_t} + \epsilon)$ cancels $c_b$ on every step up to $O(\epsilon / |c_b g|)$ when gradient clipping is inactive, while decoupled weight decay $-\eta\alpha w_t$ depends only on $\eta$ and decay $\alpha$.
AdamW interference therefore stems from the $\lambda\gamma_b$ weight ratio, batch-to-batch variation in $c_b$ desynchronizing $\hat{v}_t$, and plausibly from cross-term elevation of coordinatewise $\sqrt{\hat{v}_t}$ denominators on coordinates shared with near-orthogonal $g_O$ components.
\end{proof}

\begin{proof}[Proof of Lemma~\ref{lem:targets}]
Let $h$ denote the interaction history, $s$ the underlying environment state, and $a$ the executed action, and split the observation into a verbatim action-echo prefix $E(a)$ followed by a state-dependent causal suffix $V(s,a)$.
Define token log-likelihood $\ell_t(a) = \log \pi_{\mathrm{ref}}(o_t\mid h,a,o_{<t})$, assuming positive base support on each token $o_t$ under $a$ and sampled alternatives $\{a'_k\}_{k=1}^K$, and write counterfactual log-contrasts as
\begin{align*}
  P_t &= \ell_t(a) - \frac{1}{K}\sum_{k=1}^K \ell_t(a'_k).
\end{align*}
Along any echo position $E(a)$ with $\pi_{\mathrm{ref}}(o_t\mid h,a,o_{<t})\ge 1-\epsilon$ and $\pi_{\mathrm{ref}}(o_t\mid h,a'_k,o_{<t})\le \epsilon$ ($0<\epsilon<1/2$), we obtain $P_t \ge \log((1-\epsilon)/\epsilon) > 0$.
Along any state-dependent suffix position $V(s,a)$ (with $V_{<t}$ denoting prior tokens in $V(s,a)$), invariance of the base conditional law given $(h, E(a), V_{<t})$ forces $\ell_t(a)=\ell_t(a'_k)$ and hence $P_t=0$ regardless of causal action dependence.

Scalar surprisal $S_t = -\ell_t(a)$ avoids prefix invariance yet assigns large values to rare incidental noise.
At $\lambda=1$, across any shared batch locking action set $A$ and count $m$ of retained observation targets $M$ (with anchor penalty $R$), the pooled objective gradient satisfies
\begin{align*}
  \nabla\bigl(L_{\mathrm{pool}}(1) + \lambda_{\mathrm{kl}} R\bigr) &= \frac{|A|}{|A|+m}\nabla\bar{L}_A + \lambda_{\mathrm{kl}}\nabla R \\
                           &\quad + \frac{1}{|A|+m}\sum_{t\in M}\nabla\mathrm{CE}_t,
\end{align*}
keeping the action-CE coefficient constant across target-selection heuristics.
\end{proof}

\begin{proof}[Proof of Proposition~\ref{prop:rl} and CR2 Inference]
Fix binary rewards $r_i\in\{0,1\}$ across $K\ge 2$ independent rollouts with success rate $p_x\in(0,1)$.
A mixed group $M=\{0 < \sum_i r_i < K\}$ occurs with probability $q_x = 1 - p_x^K - (1-p_x)^K$, group reward variance $v_m = m(K-m)/K^2$, and standardization gain $c_x = \E[v_m/(\sqrt{v_m}+\epsilon)\mid x,M]$.
Conditioning task sampling on $M$ reweights task law $\rho(x)$ to $P(x\mid M) = \rho(x)q_x/q$ ($q = \E_\rho[q_x] > 0$).
Let $T_i$ be the trajectory-averaged assistant log-gradient; conditional on retained mixed groups, the expected minibatch policy gradient equals
\begin{equation*}
  \frac{1}{q}\E_\rho\!\left[q_x c_x\bigl(\E[T_i\mid x,r=1]-\E[T_i\mid x,r=0]\bigr)\right],
\end{equation*}
carrying no global factor $q$, while arm-$j$ retained mixed-group counts $V_j$ shift optimizer update counts $S_j = \lfloor V_j/4 \rfloor$ across arms under fixed rollout budgets.

For confirmatory contrasts $\hat{\theta} = \sum_h c_h \bar{D}_h$ over paired task differences $D_i$ (stratum mean $\bar{D}_h$ and weight $c_h$) with whole clusters $g$ spanning active strata $h$ (cell count $n_{gh}$, stratum count $n_h$, within-cell share $p_{gh} = n_{gh}/n_h < 1$), CR2 covariance and Satterthwaite degrees of freedom satisfy
\begin{align*}
  \widehat{V}_{\mathrm{CR2}} &= \sum_g s_g^2, \\
  s_g &= \sum_h \frac{c_h}{n_h\sqrt{1-p_{gh}}}\sum_{i\in(g,h)}(D_i-\bar{D}_h), \\
  Q &= \sum_h \frac{c_h^2}{n_h}\left(\operatorname{diag}\!\left(\frac{p_{\cdot h}}{1-p_{\cdot h}}\right) - r_h r_h^\top\right), \\
  \nu_{\mathrm{Satt}} &= \frac{(\operatorname{tr} Q)^2}{\operatorname{tr}(Q^2)},
\end{align*}
with vector entry $r_{gh} = p_{gh}/\sqrt{1-p_{gh}}$.
\end{proof}

\section{Archival Diagnostic: LoRA Residual Geometry}
\label{app:lora_geom}

For completeness against parameter-space hypotheses, we archive the rank-constrained LoRA residual check excluded from causal claims after pre-registered variance gating.
Let $W = \Delta W$ denote effective weight updates under a frozen backbone and define centered subtractions $X = W_{\mathrm{align}} - W_{\mathrm{act}}$ and $Y = W_{\mathrm{shuf}} - W_{\mathrm{act}}$ relative to a shared Action-Only reference $W_{\mathrm{act}}$.
Under independent centered noise with trace $t$ and replicate batch noise $t_{\mathrm{batch}} = \tfrac{1}{2}\|W_{\mathrm{act}} - W_{\mathrm{act}}'\|^2$,
\begin{align*}
  \E\ip{X}{Y} &= \ip{u}{v} + t, \qquad \E\|X\|^2 = \|u\|^2 + 2t, \\
  \eta_{\mathrm{batch}} &= \frac{2t_{\mathrm{batch}}}{\|X\|^2}.
\end{align*}
Across our executed audits, batch noise ratios triggered pre-registered uncertainty gates ($\eta_{\mathrm{batch}} \ge 0.50$), showing that weight-subtraction cosines alone cannot identify signal interference directions cleanly.
All mechanistic conclusions therefore rest strictly on functional gradients, closed-loop execution, KL divergences, and world-model probes.

\begin{table*}[t]
  \centering
  \scriptsize
  \setlength{\tabcolsep}{3.0pt}
  \begin{tabular}{@{}llll@{}}
    \toprule
    \textbf{Component} & \textbf{ScienceWorld / ALFWorld} & \textbf{InterCode-SQL} & \textbf{Online GRPO (Both)} \\
    \midrule
    Backbones & Llama-3.1-8B-Inst, Qwen3-4B/8B & Qwen3-4B (thinking disabled) & Same SFT init per arm \\
    LoRA Config & Rank 64, $\alpha=128$, dropout $0.05$ & Rank 64, $\alpha=128$, dropout $0.05$ & Continual rank-64 LoRA \\
    Optimizer & AdamW, $\beta=(0.9,0.95)$, decay $0.01$ & AdamW, $\beta=(0.9,0.95)$, decay $0.01$ & AdamW, clipping rate logged \\
    Learning Rate & $2\times 10^{-5}$ / $1\times 10^{-4}$ (5\% warmup) & $2\times 10^{-4}$ / $2\times 10^{-5}$ (10\% warmup) & $\beta_{\mathrm{kl}}=0.01$ to own Iter-0 \\
    Steps / Batch & 324 steps ($\sim 2$ epochs), batch $4$ & 243 steps ($3$ epochs), batch $8$ & 6 pools $\times 250$ tasks, $K=4$ \\
    Evaluation & Greedy + seeds 101--103 ($T=0.7$) & Greedy + seeds 101--103 + $n=16$ & Same dev panel (200 tasks) \\
    \midrule
    Dev Compute & \multicolumn{3}{@{}l}{Dual RTX 4090 (48 GB): 17-arm SFT closure ($24.3$ active / $24.9$ allocated GPUh); RL and mismatch ($20.7$ active / $21.5$ allocated GPUh)} \\
    Sealed Compute & \multicolumn{3}{@{}l}{Dual A100-SXM4 (40 GB): 14 confirmatory arms, 15,318 episodes ($10.1$ active / $10.3$ allocated GPUh, $98.0\%$ dual-GPU efficiency)} \\
    \bottomrule
  \end{tabular}
  \caption{\textbf{Locked hyperparameter and compute schedule across domains.} Compute figures report active and allocated GPU-hours for final development closure and sealed confirmation, excluding earlier exploratory runs.}
  \label{tab:app_repro}
\end{table*}

\section{Reproducibility Checklist and Compute Summary}
\label{app:repro}

All experiments run on PyTorch 2.6.0 (CUDA 12.4), Transformers 4.52.4, and vLLM 0.8.5.post1 (with version-0 engine mode enabled) alongside OpenJDK 17.0.9 for ScienceWorld 1.2.3 and ALFWorld 0.4.2.
Table~\ref{tab:app_repro} summarizes locked configurations and compute accounting across domains; training splits contain 648 cleaned trajectories per benchmark (all fitting within 4,096 tokens without truncation).

\section{Qwen3 Template Forensics and Offline NLL Backtest}
\label{app:forensics}

\begin{table*}[t]
  \centering
  \scriptsize
  \setlength{\tabcolsep}{3.0pt}
  \begin{tabular}{@{}lccccc@{}}
    \toprule
    \multicolumn{6}{@{}l}{\emph{Panel A: Qwen3-4B ScienceWorld chat-template alignment ($\lambda_{\mathrm{kl}}=0$, $\mathrm{lr}=2\times 10^{-5}$; U: unaligned, A: aligned)}} \\
    \textbf{Arm / Cohort} & \textbf{Step-0 CE (U\,$\to$\,A)} & \textbf{Unal.\ Fallback} & \textbf{Align.\ Fallback} & \textbf{Mean P@1 (U\,$\to$\,A)} & \textbf{Aligned Contrast ($p_{\mathrm{perm}}$)} \\
    \midrule
    Frozen Base & -- & 0.020\% (1/4,911) & -- & -- & Unadapted base model \\
    Action-Only & $7.62 \to 4.00$ & 20.6--23.7\%$^\dagger$ & 0.000\% & $19.33\% \to 24.50\%$ & Reference SFT arm \\
    Separate Mean & $7.62 \to 4.00$ & 20.6--23.7\%$^\dagger$ & 0.000\% & $13.83\% \to \textbf{33.00\%}$ & $+8.50$~pp vs.\ AO ($10^{-4}$) \\
    Global Pooled & $7.62 \to 4.00$ & 20.6--23.7\%$^\dagger$ & 0.000\% & $13.67\% \to 28.50\%$ & $-4.50$~pp vs.\ Sep.\ Mean ($0.0389$) \\
    \midrule
    \multicolumn{6}{@{}l}{\emph{Panel B: Offline action-NLL calibration audit across 32 non-action-only SFT runs and 6-round GRPO endpoint ranking}} \\
    \textbf{Predictor Metric} & \textbf{Direction Accuracy} & \textbf{GRPO Spearman $\rho$} & \textbf{$p$-value} & \multicolumn{2}{l}{\textbf{Audit Takeaway}} \\
    \midrule
    Offline $\Delta\mathrm{NLL}_{\mathrm{act}}$ vs.\ AO & 50.0\% (16/32) & 0.5357 & 0.2152 & \multicolumn{2}{l}{Unreliable online RL predictor} \\
    Closed-Loop SFT Mean P@1 & Pre-registered endpoint & \textbf{0.8929} & \textbf{0.0068} & \multicolumn{2}{l}{Strongly tracks 6-round GRPO} \\
    \bottomrule
  \end{tabular}
  \caption{\textbf{Qwen3-4B chat-template alignment forensics and offline NLL calibration audit.} Columns labeled $(\mathrm{U}\to\mathrm{A})$ pair unaligned versus aligned prefix headers. $^\dagger$All three unaligned SFT arms fall within $20.6\%$--$23.7\%$ parse fallbacks; on unaligned Action-Only, $1{,}157/1{,}193$ fallback steps ($97.0\%$) terminate immediately after reasoning before emitting an action.}
  \label{tab:app_forensics}
\end{table*}

Auditing unanchored Qwen3-4B ScienceWorld runs revealed why unaligned SFT checkpoints failed to parse actions cleanly relative to the frozen base model (Table~\ref{tab:app_forensics}, Panel~A).
Training helper headers omitted the empty reasoning closing tag appended during chat-template inference, inflating Step-0 action loss and causing early end-of-sequence termination directly after reasoning before emitting an action.
Restoring exact chat-template alignment eliminates parse fallbacks and cuts Step-0 action loss, lifting Mean Pass@1 across all three objectives and placing Separate Mean ahead of both Action-Only and Global Pooled.

We also checked whether offline teacher-forced action NLL could replace closed-loop simulation as a primary selection signal (Table~\ref{tab:app_forensics}, Panel~B).
Across non-action-only configurations in our calibration audit, offline NLL changes matched closed-loop policy direction at chance and ranked six-round GRPO endpoints weakly, whereas SFT Mean Pass@1 tracked downstream GRPO outcomes strongly, motivating our choice of closed-loop Mean Pass@1 as the sole confirmatory endpoint.

\section{Extended Exploratory Breakdowns and Token Ratios}
\label{app:extended}

Table~\ref{tab:app_extended} organizes corpus verbosity distributions, within-domain dose sweeps, mismatch purity checks, and multi-seed supplementary development evaluations referenced in Sections~\ref{sec:mechanism} and \ref{sec:experiments}.

\begin{table*}[t]
  \centering
  \scriptsize
  \setlength{\tabcolsep}{3.0pt}
  \begin{tabular}{@{}p{3.2cm}>{\raggedright\arraybackslash}p{3.9cm}>{\raggedright\arraybackslash}p{8.0cm}@{}}
    \toprule
    \textbf{Audit / Cohort} & \textbf{Scope / Manipulation} & \textbf{Verified Exploratory Measurement} \\
    \midrule
    Verbosity $\gamma$ (648 trajs) & ScienceWorld (324 batches, batch 4) & Batch mean $4.1133$ ($1.1237$--$6.9467$), $\E_b[c_b(1)]=0.2024$, KL $5.11\times$; ep.\ mean $4.0854$, P99 $11.93$, max $22.36$ \\
    Verbosity $\gamma$ (648 trajs) & ALFWorld / InterCode-SQL & ALF batch mean $2.76$ (corpus-wide $2.7690$, ep.\ mean $2.7069$, P99 $5.20$, max $11.63$); SQL batch mean $1.16$ (corpus-wide $1.1534$, ep.\ mean $1.1760$, range $0.41$--$2.51$) \\
    \midrule
    SW Dose Sweep ($\lambda_{\mathrm{kl}}=0.05$) & $\lambda \in \{1.0, 0.50, 0.28, 0.0\}$ & Mean P@1 $24.00 \to 36.17 \to 38.67 \to 42.33\%$; CE $0.1327 \to 0.0524$; $\mathrm{ObsKL}=0.475$--$0.484$ ($\lambda>0$; $0.102$ at $\lambda=0$) \\
    SQL High Dose ($\lambda_{\mathrm{kl}}=0$) & $\lambda = 3.57$ ($\lambda\gamma = 4.13$) & Mean P@1 $63.67\%$ vs.\ Action-Only $60.67\%$ (greedy $63.50\%$ vs.\ $60.00\%$, CE $0.0238$) \\
    SQL Mismatch Purity & Random vs.\ Same-DB Mismatch & Random $98.85\%$ foreign DB; Same-DB $100.0\%$ same-DB, $99.88\%$ distinct ($-9.66$~pp vs.\ Aligned, $p_{\mathrm{perm}}=3{\cdot}10^{-4}$) \\
    \midrule
    Matched-Count Surprisal & $345.7$ tok/batch ($c_b=0.4997$) & Step-0 probe $304.5$ tok; cosines $\in [-0.06, +0.06]$; SW Pooled non-echo WM $86.50\%$ vs.\ Action-Only $79.75\%$ ($p=7.1{\cdot}10^{-4}$) \\
    Observation NLL vs.\ Base & All 6 audited Action-Only configs & Action-Only lowers observation NLL relative to frozen base checkpoint across all 6 configurations \\
    SW GRPO Iter-6 Syntax & Seed-1 sampled rollout audit & Pooled syntax errors $46.93\%$ of invalid ($1{,}868/3{,}980$; step-pooled invalid rate $42.22\% = 3{,}980/9{,}426$ vs.\ seed-averaged $42.17\%$ in Table~\ref{tab:rl}) vs.\ Separate Mean $10.38\%$ ($287/2{,}765$; $25.51\%$ invalid); $2.17\times$ Underfit KL \\
    \midrule
    SW Seed-2 & Anchored SFT ($\mathrm{lr}=2\cdot 10^{-5}$) & Action-Only $42.17\%$ vs.\ Separate Mean $36.67\%$ Mean P@1 \\
    SW Seed-1 High-LR & Unanchored $\mathrm{lr}=10^{-4}$, seed \texttt{20261126} & Normalized Mean $42.67\%$ ($42.00\%$ greedy, $54.00\%$ P@3, CE $0.0263$; $p_{\mathrm{perm}}=0.1657$ vs.\ Seed-1 $\mathrm{lr}=10^{-4}$ Separate Mean $45.33\%$) \\
    ALF Seed-2 \& Shuffled S1 & Anchored SFT ($\mathrm{lr}=2\cdot 10^{-5}$) & Seed-2 $81.67\%$ vs.\ $68.83\%$ ($-12.84$~pp, $p_{\mathrm{perm}}=10^{-4}$); Seed-1 Shuffled $70.17\%$ ($\mathrm{ObsKL}=0.878$; interaction $p=3.7{\cdot}10^{-6}$) \\
    SQL 3-Seed GRPO Iter-6 & Seeds S1, S2, S3 (16-draw coverage) & Action-Only $69.72{\pm}0.25\%$ ($84.17\%$ Pass@16); Pooled $70.11{\pm}2.61\%$ ($84.33\%$); Separate Mean $69.17{\pm}2.84\%$ ($85.67\%$; S3 $70.00/73.50/85.00\%$) \\
    \bottomrule
  \end{tabular}
  \caption{\textbf{Extended exploratory diagnostics and verbosity distributions across benchmarks.} All $p$-values are exploratory two-sided paired tests; high-learning-rate Normalized Mean runs under Seed-1 initialization (\texttt{20261126}) matching all $\mathrm{lr}=10^{-4}$ arms in Table~\ref{tab:budget_backbone}.}
  \label{tab:app_extended}
\end{table*}

\section{OSF Pre-Registration Summary, Shrinkage, and Lock Audit}
\label{app:osf}

\begin{table*}[t]
  \centering
  \scriptsize
  \setlength{\tabcolsep}{1.5pt}
  \begin{tabular}{@{}lccccccc@{}}
    \toprule
    \multicolumn{8}{@{}l}{\emph{Panel A: Embargoed OSF Open-Ended Registration and Pre-Opening Split Verification (110/110 Active Checksums Passed)}} \\
    \textbf{Audit Record} & \multicolumn{7}{@{}>{\raggedright\arraybackslash}p{12.2cm}@{}}{\textbf{Verified Metadata and Hash Record}} \\
    \midrule
    OSF Registration & \multicolumn{7}{@{}>{\raggedright\arraybackslash}p{12.2cm}@{}}{Frozen 2026-12-14 11:56 UTC (embargo through 2027-12-14); \url{https://osf.io/5rc8y/overview?view_only=9bcdd244f0e04511b0f718164c4ffa2a}} \\
    Locked SHA-256 & \multicolumn{7}{@{}>{\raggedright\arraybackslash}p{12.2cm}@{}}{Manifest \texttt{2ee13b0f2ed85271\allowbreak fa2d553c867bdeed\allowbreak 8e5fa736fed8631b\allowbreak c2a0b3a2a98200e8}; CR2 scripts \texttt{20fadf8a...} / \texttt{cdab7906...}} \\
    Window \& Splits & \multicolumn{7}{@{}>{\raggedright\arraybackslash}p{12.2cm}@{}}{Evaluated 12:50--18:00 UTC; zero overlap in ScienceWorld (261 tasks), Spider Dev (1,034 queries across 20 DBs), and ALFWorld trials (214 tasks, 76 seen scenes).} \\
    \midrule
    \multicolumn{8}{@{}l}{\emph{Panel B: Development-to-Sealed Shrinkage, Post-Hoc 80\% Power MDEs (noncentral $t_{\nu_{\mathrm{Satt}}}$), and Seen / Unseen Strata ($A-B$)}} \\
    \textbf{Contrast} & \textbf{Dev $\hat{\theta}_{\mathrm{dev}}$} & \textbf{Sealed $\hat{\theta}_{\mathrm{sealed}}$} & \textbf{Shrink.} & \textbf{80\% MDE} & \textbf{Seen $\Delta$ ($p$)} & \textbf{Unseen $\Delta$ ($p$)} & \textbf{Stratum Scope} \\
    \midrule
    H1 (SW 3-seed AO vs.\ Pool.) & $+$18.67 & $+$14.05 & $0.75\times$ & $11.80$ & $+$12.90 (0.0069) & $+$14.91 (0.0015) & 112 seen / 149 unseen \\
    H2 (SW Norm.\ vs.\ Pool.) & $+$12.33 & $+$7.66 & $0.62\times$ & $9.77$ & $+$7.14 (0.0944) & $+$8.05 (0.0210) & 112 seen / 149 unseen \\
    H3 (ALF S1 AO vs.\ Pool.) & $+$12.00 & $+$8.72 & $0.73\times$ & $12.39$ & $+$4.58 (0.3915) & $+$11.19 (0.0544) & 80 seen / 134 unseen \\
    H4 (SQL Align.\ vs.\ Same-DB) & $+$9.66 & $+$4.48 & $0.46\times$ & $3.64$ & -- & -- & 1,034 unseen-DB queries \\
    H5 (SW GRPO Sep.\ vs.\ Pool.) & $+$5.67 & $+$4.85 & $0.86\times$ & $9.57$ & $+$7.14 (0.1199) & $+$3.13 (0.3777) & 112 seen / 149 unseen \\
    \midrule
    \multicolumn{8}{@{}l}{\emph{Panel C: H1 Individual Seed Sealed Contrasts (Action-Only minus Global Pooled on ScienceWorld $N=261$, CR2 Inference)}} \\
    H1 Per-Seed & \multicolumn{2}{l}{Seed 1: $+$12.90 pp ($p{=}0.0034$)} & \multicolumn{2}{l}{Seed 2: $+$15.58 pp ($p{=}0.0010$)} & \multicolumn{2}{l}{Seed 3: $+$13.67 pp ($p{=}0.0076$)} & Mean $14.05 \pm 1.38$ pp \\
    \bottomrule
  \end{tabular}
  \caption{\textbf{OSF pre-registration audit, effect shrinkage, post-hoc power bounds, and stratum breakdowns.} All differences $\hat{\theta}$ and MDEs are in percentage points (pp); post-hoc MDEs report the two-sided difference required for 80\% power at $\alpha=0.05$ using realized CR2 standard errors.}
  \label{tab:app_power}
\end{table*}

\begin{table*}[t]
  \centering
  \scriptsize
  \setlength{\tabcolsep}{3.1pt}
  \begin{tabular}{@{}llrrrrrr@{}}
    \toprule
    \textbf{Arm} & \textbf{Suite ($N$)} & \textbf{Mean P@1} & \textbf{Pass@3} & \textbf{Seeds 101 / 102 / 103} & \textbf{Seen / Unseen P@1} & \textbf{Fallback\%} & \textbf{Inv.\ / Err\%} \\
    \midrule
    H1-A1 (Action-Only S1) & SW (261) & 32.44\% & 50.96\% & 30.65 / 35.25 / 31.42\% & 35.42 / 30.20\% & 0.000 & 24.67\% \\
    H1-B1 (Global Pooled S1) & SW (261) & 19.54\% & 35.63\% & 19.16 / 18.39 / 21.07\% & 23.51 / 16.55\% & 0.525 & 32.04\% \\
    H1-A2 (Action-Only S2) & SW (261) & 34.10\% & 49.43\% & 35.25 / 31.80 / 35.25\% & 36.90 / 31.99\% & 0.000 & 23.03\% \\
    H1-B2 (Global Pooled S2) & SW (261) & 18.52\% & 32.95\% & 18.77 / 17.24 / 19.54\% & 22.92 / 15.21\% & 0.633 & 35.44\% \\
    H1-A3 (Action-Only S3) & SW (261) & 33.08\% & 48.66\% & 29.89 / 37.16 / 32.18\% & 34.52 / 31.99\% & 0.000 & 24.71\% \\
    H1-B3 (Global Pooled S3) & SW (261) & 19.41\% & 35.25\% & 18.77 / 18.39 / 21.07\% & 21.73 / 17.67\% & 0.651 & 34.09\% \\
    \midrule
    H2-A (Norm.\ Mean, $\lambda_{\mathrm{kl}}=0$) & SW (261) & 30.27\% & 41.00\% & 29.89 / 30.65 / 30.27\% & 30.06 / 30.43\% & 0.000 & 30.44\% \\
    H2-B (Global Pooled, $\lambda_{\mathrm{kl}}=0$) & SW (261) & 22.61\% & 36.40\% & 21.84 / 22.22 / 23.75\% & 22.92 / 22.37\% & 0.000 & 36.60\% \\
    \midrule
    H3-A (Action-Only S1) & ALF (214) & 81.31\% & 90.19\% & 82.71 / 80.37 / 80.84\% & 77.08 / 83.83\% & 0.000 & 2.69\% \\
    H3-B (Global Pooled S1) & ALF (214) & 72.59\% & 87.85\% & 71.96 / 69.16 / 76.64\% & 72.50 / 72.64\% & 0.063 & 8.24\% \\
    \midrule
    H4-A (Aligned Pooled) & Spider (1,034) & 57.35\% & 64.02\% & 57.64 / 57.35 / 57.06\% & -- / -- & 0.000 & 4.57\% \\
    H4-B (Same-DB Mismatch) & Spider (1,034) & 52.87\% & 59.67\% & 53.19 / 53.38 / 52.03\% & -- / -- & 0.009 & 7.64\% \\
    \midrule
    H5-A (GRPO Iter-6 Sep.\ Mean) & SW (261) & 39.46\% & 55.56\% & 40.61 / 36.40 / 41.38\% & 46.13 / 34.45\% & 2.694 & 27.08\% \\
    H5-B (GRPO Iter-6 Pooled) & SW (261) & 34.61\% & 50.96\% & 37.16 / 32.18 / 34.48\% & 38.99 / 31.32\% & 1.515 & 45.75\% \\
    \bottomrule
  \end{tabular}
  \caption{\textbf{Full 14-arm sealed evaluation breakdown across 15,318 episodes ($T=0.7$, $\mathrm{top}\text{-}p=0.95$).} Query-error rates for H4 exclude wall-clock or virtual-machine (VM) instruction timeouts ($0.705\%$ vs.\ $0.203\%$).}
  \label{tab:app_stage4}
\end{table*}

Prior to sealed evaluation, all active harness, manifest, and split checksums passed verification before and after execution, and our embargoed OSF registration froze the manifest and CR2 statistics scripts 54 minutes ahead of evaluation (Table~\ref{tab:app_power}, Panel~A).
Post-opening split audits confirm zero canonical task or database overlap across ScienceWorld and Spider Dev, and zero trial overlap across ALFWorld under the official seen-scene split.
Across confirmatory contrasts, Panel~B documents expected regression-to-the-mean shrinkage from exploratory development selection alongside post-hoc 80\% minimum detectable effects, illustrating the precision limits of cluster-robust inference with small cluster counts and single training seeds.
Panels~B and C record consistent positive Action-Only advantages across seen and unseen strata as well as all three H1 seeds, while Table~\ref{tab:app_stage4} details complete per-arm metrics across all 15,318 sealed episodes.

\section{Qualitative Trajectory Contrasts}
\label{app:qualitative}

We present two audited non-sealed development contrasts illustrating the closed-loop failure modes behind quantitative degradation.

\paragraph{ScienceWorld trajectory (find-animal, Seed 101, $T=0.7$).}
On a multi-room animal retrieval task requiring locating an animal, focusing on it, and placing it in the living room red box, Global Pooled begins Step 1 with a thought-only early stop (falling back to ``look around''), focuses on an adult bee by Step 5, and collapses into a 24-step malformed-syntax loop (repeating unparseable transfers and clipped navigations like ``go to'' and ``go kitchen''), failing at 30 steps with 24 invalid actions.
This step-level failure illustrates the broader Iteration-6 syntax collapse documented quantitatively in Table~\ref{tab:app_extended} (Appendix~\ref{app:extended}).
On the exact same task under identical seed 101, both Separate Mean and Normalized Mean navigate cleanly through the greenhouse to outside, focus and pick up the dove, return to the living room, and complete the task in 10 steps with zero invalid actions.

\paragraph{SQL trajectory (manufactory database, greedy).}
Asked for the total revenue of firms in Tokyo or Taiwan, Turn-0 inspection returns database tables \texttt{Manufacturers} and \texttt{Products}.
Under Same-DB Mismatch, it ignores those tables, queries \texttt{PRAGMA} \texttt{table\_info(Companies);} at Turn~1 (receiving an empty schema header), and submits a hallucinated query referencing \texttt{Companies}, \texttt{Revenue\_Billion}, and \texttt{Headquarter\_City} at Turn~2, failing with \texttt{Error: no such table: Companies}.
On the exact same query, Aligned Pooled inspects \texttt{PRAGMA} \texttt{table\_info(Manufacturers);}, reads the true columns \texttt{Headquarter} and \texttt{Revenue}, and executes:
\begin{quote}
\small\ttfamily\raggedright
SELECT SUM(Revenue) FROM Manufacturers WHERE Headquarter = 'Tokyo' OR Headquarter = 'Taiwan';
\end{quote}
matching gold execution (\texttt{250.0}) in three turns.

\end{document}